\documentclass[letterpaper]{article} 
\usepackage{aaai2027}  
\usepackage[hyphens]{url}  
\usepackage{graphicx} 
\usepackage{natbib}  
\usepackage{caption} 
\usepackage{amsmath,amssymb,amsfonts}
\usepackage{amsthm}
\usepackage{mathtools}
\usepackage{bm}
\usepackage{algorithm}
\usepackage{algorithmic}
\usepackage{booktabs}
\usepackage{array}
\usepackage{placeins}

\newtheorem{assumption}{Assumption}

\newtheorem{theorem}{Theorem}
\newtheorem{corollary}{Corollary}

\theoremstyle{remark}
\newtheorem{remark}{Remark}

\graphicspath{{image/}}

\title{Don’t Put All Your Trust in One Bucket: Support-Preserving LLM-Guided Restarts for High-Dimensional Bayesian Optimization}
\author{
    Yuxin Li\textsuperscript{\rm 1,2}\equalcontrib,
    Xinzhe Yuan\textsuperscript{\rm 3,1}\equalcontrib,
    Jianshu Zhang\textsuperscript{\rm 4,1},\\
    Nanyang Ye\textsuperscript{\rm 4,1},
    Tianhang Zhou\textsuperscript{\rm 5}\corresponding,
    Qinying Gu\textsuperscript{\rm 1}\corresponding
}
\affiliations{
    \textsuperscript{\rm 1}Shanghai Artificial Intelligence Laboratory\quad \textsuperscript{\rm 2}Zhejiang University\\
    \textsuperscript{\rm 3}Harbin Institute of Technology\quad \textsuperscript{\rm 4}Shanghai Jiao Tong University\\
    \textsuperscript{\rm 5}China University of Petroleum (Beijing)\\
    zhouth@cup.edu.cn, guqinying@pjlab.org.cn
}

\begin{document}

\maketitle

\begin{abstract}
High-dimensional scientific design is central to materials discovery and formulation optimization, but often permits only tens to hundreds of expensive evaluations, making it difficult to localize promising regions from sparse initial observations. Large language models (LLMs) can provide useful semantic guidance at this stage, but such guidance may be incomplete or misleading. We introduce Bucket-TRBO, a semantic-prior-guided restart framework that preserves support over the full search space while using
LLMs to propose candidate regions rather than predict objective values or make
direct optimization decisions. It combines LLM-guided bucket proposals, verified objective observations, and global exploration to adaptively select restart locations. LLM guidance is limited to selecting regions to explore at initialization and restart, while surrogate modeling, acquisition optimization, and trust-region adaptation remain grounded in objective observations. We show that global exploration guarantees a lower bound on hitting probability despite misleading guidance, while score-based reweighting can improve it under score--utility alignment. Experiments
on five high-dimensional scientific composition-design benchmarks show that Bucket-TRBO improves both early-stage optimization efficiency and the final solution quality over the evaluated baselines. These results demonstrate that using LLM knowledge to guide regional exploration at initialization and restarts can improve the efficiency of high-dimensional Bayesian optimization.
\end{abstract}

\section{Introduction}
Scientific optimization often involves high-dimensional design spaces, expensive evaluations, and extremely limited experimental budgets. In applications such as materials discovery, alloy design, catalyst
development, and formulation or reaction optimization \cite{macleod2020selfdriving,tran2018active,shields2021bayesian,hase2018phoenics}, each evaluation may require a physical experiment or a high-fidelity simulation, allowing only tens to hundreds of evaluations in total. As a result, the collected observations cover only a tiny fraction of the search space, making it difficult to identify promising regions before the budget is exhausted. Consequently, improving cold-start localization, rather than merely refining local optima, becomes a fundamental challenge in scientific optimization.

Bayesian optimization (BO) offers a principled framework for expensive black-box optimization using a probabilistic surrogate to balance exploration and exploitation. To improve scalability, existing high-dimensional BO approaches exploit structures such as low-dimensional embeddings, sparse variable relevance, adaptively expanded subspaces, hierarchical partitions, or local trust regions \cite{wang2016bayesian,letham2020reexamining,eriksson2019scalable,eriksson2021high,papenmeier2022increasing}. These strategies can substantially improve optimization once informative observations reveal useful structure. During cold start, however, the available data are often too sparse to determine which dimensions, subspaces, or neighborhoods are worth prioritizing. The problem is especially acute for local optimization methods, whose initialization and restart locations determine where the next block of expensive evaluations will be spent. As a result, a high-dimensional optimizer may exhaust a disproportionate fraction of its budget simply learning where to search, leaving too few evaluations to exploit the regions it eventually discovers.

Fortunately, scientific optimization is not a completely structureless black box. Variable descriptions, physical principles, experimental protocols, prior literature, and expert knowledge contain useful information about which regions of the search space are more likely to be promising. Recent advances in large language models (LLMs) have demonstrated their ability to integrate such heterogeneous scientific knowledge and provide meaningful guidance when combined with the optimization history. Rather than replacing data-driven optimization, this capability suggests that LLMs may offer valuable semantic guidance during the early stage of high-dimensional scientific optimization, where experimental observations are still scarce.

Nevertheless, semantic plausibility should not be confused with experimental reliability. LLM recommendations may be incomplete, overly generic, based on mismatched operating conditions, or unable to capture subtle high-order interactions among numerical variables. An LLM may correctly identify a relevant qualitative trend while still misranking nearby formulations, overlooking an unconventional optimum, or repeatedly recommending a familiar but suboptimal design family. Directly treating its outputs as pseudo-observations, objective predictions, or authoritative optimization decisions can therefore propagate semantic errors into the statistical model and concentrate the search prematurely. Such dependence is particularly dangerous under a small budget, because repeatedly following one plausible recommendation can eliminate opportunities to recover elsewhere. No matter how convincing its scientific rationale appears, an optimizer should not put all of its trust—or all of its experimental budget—in one bucket.

This tension leads to the central question of this work: \textbf{Can a fallible LLM serve as a constrained, coarse-grained locator for high-dimensional scientific BO—strong enough to improve early-stage localization, yet weak enough that incorrect guidance cannot remove any part of the search space from consideration?}

To address this challenge, we propose Bucket-TRBO, an LLM-guided restart framework for high-dimensional scientific Bayesian optimization that incorporates semantic guidance only into initialization and restart seeding while preserving observation-driven optimization throughout the BO loop. At initialization and each restart, the LLM proposes semantically plausible candidate regions based on domain knowledge and the optimization history. The optimizer then uses the proposed regional centers and their induced ranking, together with spatial evidence accumulated from verified objective observations, to construct a new seeding distribution. To prevent unreliable semantic priors from prematurely narrowing the search space, we introduce a support-preserving mixture strategy that always retains exploration over the entire search space. Throughout the optimization process, the LLM influences only initialization and restart seeding, while Gaussian process modeling, acquisition optimization, and trust-region updates remain entirely driven by verified objective observations, thereby decoupling knowledge-guided early localization from data-driven local optimization. Our contributions are summarized as follows:

\begin{itemize}

\item \textbf{We characterize the cold-start challenge in high-dimensional Bayesian optimization as a regional localization problem.} To the best of our knowledge, this is the first work to treat large language models as constrained coarse-grained regional locators, rather than objective predictors or direct optimization decision makers.

\item \textbf{We propose Bucket-TRBO, an LLM-assisted Bayesian optimization method designed for high-dimensional scientific problems.} By injecting the prior knowledge understood by LLMs into the optimization process through trust regions, this approach aims to accelerate scientific discovery.

\item \textbf{We establish a restart-level theoretical analysis.} Our analysis provides finite-budget target-region coverage under arbitrary guided proposals and characterizes when score-based reweighting improves restart hitting probability within a fixed retained set of implicit buckets.

\end{itemize}

\section{Related Work}

\subsection{High-dimensional Bayesian Optimization}

High-dimensional Bayesian optimization improves scalability by exploiting
low-dimensional, sparse, or localized structure. REMBO
\cite{wang2016bayesian}, ALEBO~\cite{letham2020reexamining}, and related
embedding methods~\cite{nayebi2019framework} optimize through
low-dimensional representations, while BAxUS
\cite{papenmeier2022increasing} adaptively expands nested random subspaces.
SAASBO infers sparse axis-aligned structure using sparsity-inducing GP
priors~\cite{eriksson2021high}. TuRBO fits local GPs within adaptive trust
regions and restarts contracted regions~\cite{eriksson2019scalable},
whereas LA-MCTS learns hierarchical search-space
partitions~\cite{wang2020learning}. These methods primarily infer search
structure from objective observations, making initialization and restart
placement particularly consequential under small budgets. Carefully
configured vanilla BO can also remain competitive in high-dimensional
settings~\cite{hvarfner2024vanilla}.

\subsection{Large Language Models for Bayesian Optimization}

Recent work leverages LLMs to improve different components of the BO
pipeline, including initialization, candidate generation, observations,
and surrogate modeling. LLAMBO uses LLMs to generate initialization
points and candidate solutions~\cite{liu2024large}.
ADO-LLM proposes candidates through in-context learning~\cite{yin2024adollm},
while ReasoningBO uses LLM reasoning to evaluate and select candidates proposed by BO~\cite{yang2025reasoningbo}.
BOPRO conditions the LLM on selected optimization histories~\cite{agarwal2025searching},
while ToSFiT implements Thompson sampling through online LLM fine-tuning~\cite{menet2025thompson}.

LLMs can also inform the surrogate. ChemBOMAS generates
pseudo-experiments~\cite{han2025chembomas}, and LABO treats LLM
predictions as low-fidelity observations in a joint
GP~\cite{kennedy2000predicting,chen2026labo}.
LGBO shifts the GP mean using regional preferences~\cite{yuan2026lgbo},
while CAKE constructs LLM-informed kernels~\cite{suwandi2025adaptive}.
TagBO combines ordinal judgments from an LLM with structural descriptors
to model task-specific similarities between categorical choices~\cite{yuan2026tagbo}.
LLINBO combines LLM suggestions with statistical controls~\cite{chang2025llinbo}.
Related preference- and
expert-guided BO methods incorporate comparative judgments or elicited
domain knowledge~\cite{gonzalez2017preferential,huang2022bayesian,
xu2024principled,hvarfner2024general}. Across these approaches, external
knowledge is mainly introduced at the candidate, observation, or model
level, while its use for coarse-grained restart localization remains
less explored.

\section{Preliminaries}

\subsection{High-dimensional BO Formulation}

We consider the maximization of an expensive black-box function
\[
x^\star \in \arg\max_{x\in\mathcal X} f(x),
\]
where $\mathcal X\subseteq[0,1]^d$ denotes a high-dimensional design space and each evaluation returns a verified observation $y=f(x)$.
Given an evaluation budget $T$, Bayesian optimization maintains the dataset
\[
\mathcal D_n=\{(x_i,y_i)\}_{i=1}^{n},\qquad n\leq T,
\]
after $n$ evaluations. The incumbent $x_n^\star$ is the best point observed so far.
For the sparse composition tasks considered in our experiments, the feasible domain is
\[
\mathcal X=
\left\{
x\in\mathbb R_{\geq0}^{d}:
\sum_{j=1}^{d}x_j=1,\;
\|x\|_0\leq k
\right\},
\]
where $k$ is the maximum number of active components and $\|x\|_0 := |\{j:x_j\neq 0\}|$ denotes the number of nonzero components. 
To ensure feasibility, we define an operator \(\Pi_{\mathcal X}\) that maps candidate points into \(\mathcal X\) by clipping coordinates to \([0,1]\), retaining the \(k\) largest entries, and normalizing them to sum to one. If all retained entries are zero, we set each to \(1/k\).

\subsection{Trust-Region Bayesian Optimization}

Trust-region Bayesian optimization (TuRBO) fits a local Gaussian process
around the current incumbent. Let
\(\mathcal T_t=\mathcal T(x_t^\star,L_t)\) denote the adaptive
trust region centered at \(x_t^\star\) with scale \(L_t\). The
next point is selected by
\[
x_{t+1}\in\arg\max_{x\in\mathcal T_t}\alpha_t(x),
\]
where \(\alpha_t\) is an acquisition function constructed from objective
observations. The region expands after sustained improvements and
contracts after sustained failures; a restart is triggered when
\(L_t<L_{\min}\). A restart evaluates a fresh batch of points to explore new regions before resuming local search. We index these sampling stages by \(r\), with \(r=0\) denoting initialization and \(r\geq1\) the \(r\)-th restart. For \(r\geq1\), let \(n_r\) denote the number of evaluations completed before restart \(r\). Bucket-TRBO combines semantic guidance with the observed history \(\mathcal D_{n_r}\) to construct the restart distribution while retaining TuRBO's surrogate fitting and acquisition optimization.

\section{Method}
\label{sec:method}

\begin{figure*}[t]
\centering
\includegraphics[width=0.88\textwidth]{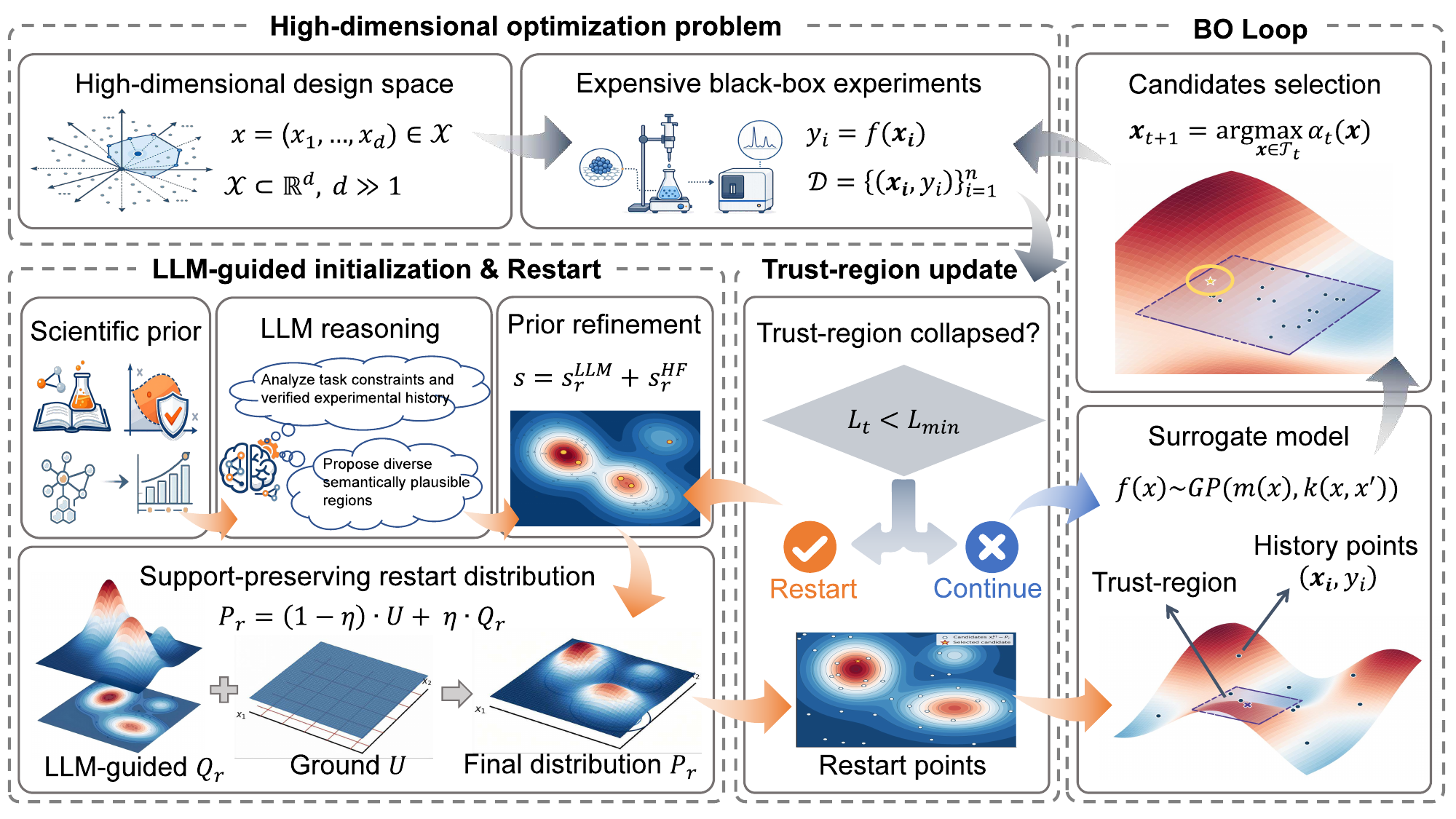}
\caption{Overview of the Bucket-TRBO workflow.}
\label{fig:method}
\end{figure*}

We propose Bucket-TRBO, a support-preserving LLM-guided restart framework
for high-dimensional Bayesian optimization. Rather than using LLMs as
objective predictors or direct decision makers, Bucket-TRBO treats them
as coarse semantic localizers. The LLM is queried only at initialization and each restart to identify promising regions for exploration. Surrogate fitting, acquisition optimization, and trust-region adaptation remain grounded in verified objective observations.

To guide exploration, we form local neighborhoods, termed \emph{buckets}, around LLM recommendations. At restarts, promising past designs also serve as centers. Bucket-TRBO ranks these buckets
using semantic consensus and favorable verified observations, constructs
a guided proposal from the highest-ranked regions, and mixes it with a
global exploration distribution to preserve access to the full search
space. This design uses semantic knowledge where data are scarce, while allowing verified evidence to adaptively reshape later
restart decisions. The overall framework is illustrated in
Figure~\ref{fig:method}.

\subsection{LLM-guided Restart Proposal}

In many scientific design problems, decision variables have physical or chemical meanings that allow LLMs to provide domain-informed guidance. For example, in materials design, prior knowledge about element interactions can help identify promising compositions even when objective observations are scarce. Accordingly, at stage \(r\), the LLM recommends designs based on the task and available history. After projection onto the feasible domain, these candidates form a multiset \(\mathcal R_r\) of proposal centers.

We augment these centers with promising evaluated designs. For \(r\geq 1\), let \(m_r\) denote the median of all objective values observed before restart \(r\). The indices of favorable observations are
\begin{equation}
\mathcal I_r^+=\{i:1\leq i\leq n_r,\; y_i\geq m_r\}.
\label{eq:positive_observations}
\end{equation}
At initialization, we set \(\mathcal I_0^+=\emptyset\). The multiset of candidate centers is
\begin{equation}
\mathcal C_r=\mathcal R_r\mathbin{\uplus}\{x_i:i\in\mathcal I_r^+\}.
\label{eq:center_set}
\end{equation}
Here, \(\uplus\) denotes multiset union, preserving duplicate entries. Each center \(c_{r,j}\in\mathcal C_r\) defines a local neighborhood that may overlap with others. We quantify the semantic consensus around each center by
\begin{equation}
s^{\mathrm{LLM}}_{r,j}
=
\sum_{z\in\mathcal R_r}K_h(c_{r,j},z),
\label{eq:llm_score}
\end{equation}
where \(K_h\) is the unnormalized Gaussian similarity kernel with bandwidth \(h>0\).
The semantic-consensus score measures how closely LLM recommendations cluster around each candidate center.

\subsection{Verified-Evidence Re-ranking}

Relying solely on semantic recommendations is risky because LLMs may
favor familiar patterns or overlook unconventional optima. Bucket-TRBO
therefore uses favorable verified observations to reinforce empirically
supported regions and revise the ranking. Specifically, each observation \(i\in\mathcal I_r^+\) receives the nonnegative weight
\begin{equation}
w_{r,i}^{\mathrm{HF}}=W\frac{y_i-m_r}{y_{n_r}^\star-m_r+\epsilon}\geq 0,
\label{eq:hf_weight}
\end{equation}
where \(y_{n_r}^\star=\max_{1\leq i\leq n_r}y_i\), \(W\geq 0\) controls the
contribution of verified evidence, and \(\epsilon>0\) ensures numerical
stability. The verified-evidence score is
\begin{equation}
s^{\mathrm{HF}}_{r,j}
=
\sum_{i\in\mathcal I_r^+}
w_{r,i}^{\mathrm{HF}}
K_h(c_{r,j},x_i),
\label{eq:hf_score}
\end{equation}
and the final regional score is
$
s_{r,j}
=
s^{\mathrm{LLM}}_{r,j}
+
s^{\mathrm{HF}}_{r,j}.
$
The verified-evidence term is a nonnegative reinforcement signal rather
than an explicit negative correction. Poor observations do not directly
reduce a region's score; favorable observations instead increase nearby
scores, reallocating relative probability through subsequent softmax
normalization.

\subsection{Support-Preserving Restart Distribution}

The candidate buckets are ranked by \(s_{r,j}\). Let
\(K_r=\min\{K,|\mathcal C_r|\}\) and
\begin{equation}
\mathcal J_r
=
\operatorname{TopK}_{K_r}
\left(
\{s_{r,j}\}_{j=1}^{|\mathcal C_r|}
\right)
\label{eq:topk_set}
\end{equation}
denote the retained bucket indices.
Their sampling probabilities are
\begin{equation}
\pi_{r,j}
=
\frac{\exp(s_{r,j}/\tau)}
{\sum_{k\in\mathcal J_r}\exp(s_{r,k}/\tau)},
\qquad
j\in\mathcal J_r,
\label{eq:center_probability}
\end{equation}
where \(\tau>0\) controls the concentration. To sample within a retained bucket, we perturb its center and enforce feasibility. The local proposal \(G_{r,j}\) is the distribution of \(\widetilde{x}=\Pi_{\mathcal X}(c_{r,j}+h\xi)\) with
\(\xi\sim\mathcal N(0,I_d)\). The guided proposal is
\begin{equation}
Q_r
=
\sum_{j\in\mathcal J_r}
\pi_{r,j}G_{r,j}.
\label{eq:guided_proposal}
\end{equation}
Thus, higher-ranked buckets are more likely to generate restart seeds,
while multiple promising regions remain active.

To prevent misleading guidance from concentrating all evaluations in a
narrow region, Bucket-TRBO uses
\begin{equation}
P_r=(1-\eta)U+\eta Q_r,
\label{eq:support_mixture}
\end{equation}
where \(U\) is a global exploration distribution with full support on \(\mathcal X\), and \(0\leq\eta<1\) controls the contribution of the guided proposal. When guidance is useful, \(Q_r\) concentrates restart probability around
high-scoring regions; when it is unreliable, \(U\) preserves access to
the remaining search space. The ranking therefore influences where
TuRBO restarts without modifying its surrogate or treating an LLM
recommendation as an evaluated solution.

\subsection{Optimization Procedure}

Algorithm~\ref{alg:bucket_trbo} summarizes the overall optimization procedure of Bucket-TRBO. At initialization and each restart, we sample and evaluate a batch from the support-preserving mixture based on LLM recommendations and available observations. The trust region is subsequently centered on the best point observed so far, and local optimization proceeds without further LLM intervention until the next restart or budget exhaustion.

\begin{algorithm}[t]
\caption{Bucket-TRBO}
\label{alg:bucket_trbo}
\begin{algorithmic}[1]

\REQUIRE
Objective $f$, evaluation budget $T$, initialization size $n_0\leq T$, fixed restart batch size $b$, LLM, global exploration distribution $U$, and mixture weight $\eta$.
\ENSURE Best evaluated design.
\STATE Initialize $\mathcal D\leftarrow\emptyset$, $n\leftarrow0$, and $r\leftarrow0$.
\STATE Query the LLM for candidate designs.
\STATE Construct the initial distribution $P_0$ using Eqs.~\eqref{eq:center_set}--\eqref{eq:support_mixture}.
\STATE Sample $n_0$ points from $P_0$, evaluate them using $f$, add the observations to $\mathcal D$, and set $n\leftarrow n_0$.
\STATE Initialize TuRBO using the observations in $\mathcal D$.
\WHILE{$n<T$}
    \STATE Run budget-aware TuRBO until a restart is triggered or the budget is exhausted, updating $\mathcal D$ and $n$.
    \IF{$T-n\geq b$}
        \STATE Set $r\leftarrow r+1$ and query the LLM for candidate designs using the current observation history.
        \STATE Form and rank buckets using Eqs.~\eqref{eq:positive_observations}--\eqref{eq:hf_score}.
        \STATE Form the guided proposal $Q_r$ using Eqs.~\eqref{eq:topk_set}--\eqref{eq:guided_proposal} and set the restart distribution to $P_r=(1-\eta)U+\eta Q_r$.
        \STATE Sample $b$ points from $P_r$, evaluate them using $f$, add the observations to $\mathcal D$, and set $n\leftarrow n+b$.
        \STATE Reset the trust region using the best design in the updated dataset $\mathcal D$ as its center.
    \ENDIF
\ENDWHILE
\RETURN the best evaluated design in $\mathcal D$.
\end{algorithmic}
\end{algorithm}

\section{Theoretical Guarantee}
\label{sec:theory}

Our analysis focuses on the restart-stage seeding mechanism of
Bucket-TRBO rather than on the global convergence or regret properties of
TuRBO. We characterize two complementary properties: coverage of
baseline-supported regions under arbitrary guided proposals, and the
condition under which score-based reweighting improves target-region
hitting probability within a fixed retained set of implicit buckets.
Appendix~\ref{sec:supp_theory} gives the proofs.

\subsection{Support-Preserving Exploration}

Let \(\mathcal H_r\) denote the information available before sampling at restart \(r\), including its batch size \(b_r\). Algorithm~\ref{alg:bucket_trbo} fixes \(b_r=b\) but adapts restart timing. We sample
\begin{equation}
X_{r,1},\ldots,X_{r,b_r}\mid\mathcal H_r
\overset{\mathrm{i.i.d.}}{\sim} P_r,
\label{eq:restart_batch}
\end{equation}
where \(P_r\) is the mixture in Eq.~\eqref{eq:support_mixture},
\(Q_r\) is the ranked guided proposal, and \(U\) is the baseline
distribution. Assuming \(0\leq\eta<1\), any measurable
\(A\subseteq\mathcal X\) with \(U(A)>0\) satisfies
\[
P_r(A)\geq(1-\eta)U(A)>0,
\]
so support preservation is defined relative to \(U\).

\begin{assumption}[Non-vanishing baseline reachability]
Let \(\mathcal A_\gamma=\{x\in\mathcal X:f(x)\geq\gamma\}\) be a measurable
target region. There exists \(\underline u>0\) such that
\[
U(\mathcal A_\gamma)\geq \underline u.
\]
\label{ass:baseline_reachability}
\end{assumption}
This assumption only requires the baseline distribution to reach the
target region and imposes no condition on the quality of the
LLM-induced ranking or the guided proposal \(Q_r\). The following result
shows that misleading guidance cannot eliminate regions covered by the
baseline distribution.
\begin{theorem}[Support-preserving batch coverage]
\label{thm:batch_coverage}
Under Assumption~\ref{ass:baseline_reachability}, the conditional
probability that the restart-stage batch reaches
\(\mathcal A_\gamma\) satisfies
\begin{equation}
    \mathbb P(S_r\mid\mathcal H_r)
    \geq
    1-
    \left[
        1-(1-\eta)\underline u
    \right]^{b_r},
    \label{eq:batch_coverage_bound}
\end{equation}
where
\[
S_r=
\left\{
\exists\,j\in\{1,\ldots,b_r\}:
X_{r,j}\in\mathcal A_\gamma
\right\}
\]
is the batch-level hitting event. Let \(T_{\mathrm{hit}}=\inf\{r\geq1:S_r\}\).
For fixed \(R\) and deterministic \(B_R\leq\sum_{r=1}^R b_r\),
\begin{equation}
    \mathbb P(T_{\mathrm{hit}}>R)
    \leq
    \left[
        1-(1-\eta)\underline u
    \right]^{B_R}.
    \label{eq:finite_seed_bound}
\end{equation}
If \(b_r\geq b_{\min}>0\) uniformly, take \(B_R=Rb_{\min}\). If restarts continue indefinitely under this bound,
\begin{equation}
    \mathbb E[T_{\mathrm{hit}}]
    \leq
    \frac{1}{
        1-[1-(1-\eta)\underline u]^{b_{\min}}
    }.
    \label{eq:expected_restart_bound}
\end{equation}
\end{theorem}
Under adaptive stopping, Eq.~\eqref{eq:finite_seed_bound} bounds the probability that at least \(R\) restarts occur and all of the first \(R\) miss \(\mathcal A_\gamma\).

\subsection{When Does Guided Ranking Help?}

We next analyze score-based reweighting among the implicit buckets
retained after the Top-\(K\) step. Conditioned on \(\mathcal H_r\), let
\(\mathcal J_r\) be fixed and let \(G_{r,j}\), \(j\in\mathcal J_r\),
denote the local proposal distribution associated with center
\(c_{r,j}\). Define the restart utility of component \(j\) as
\begin{equation}
    a_{r,j}
    =
    G_{r,j}(\mathcal A_\gamma),
    \qquad j\in\mathcal J_r,
    \label{eq:component_utility}
\end{equation}
which is the probability that a seed sampled from this component reaches
the target region.
Let \(s_{r,j}\) denote the regional score constructed from semantic
consensus and nonnegative verified-evidence reinforcement. With inverse
temperature \(\beta=1/\tau\), define
\begin{equation}
\begin{aligned}
    \pi_{r,j}(\beta)
    &= \frac{\exp(\beta s_{r,j})}
    {\sum_{k\in\mathcal J_r}\exp(\beta s_{r,k})},\\
    Q_r(\beta)
    &= \sum_{j\in\mathcal J_r}\pi_{r,j}(\beta)G_{r,j},
\end{aligned}
    \label{eq:guided_proposal_beta}
\end{equation}
and the corresponding guided success probability
\begin{equation}
    q_r(\beta)
    =
    Q_r(\beta)(\mathcal A_\gamma)
    =
    \sum_{j\in\mathcal J_r}
    \pi_{r,j}(\beta)a_{r,j}.
    \label{eq:guided_utility}
\end{equation}
Here, \(q_r(0)\) corresponds to uniform sampling among the retained
components.

\begin{theorem}[Score--utility covariance identity]
\label{thm:covariance}
Conditioned on \(\mathcal H_r\) and the retained set \(\mathcal J_r\),
with the component distributions, scores, and utilities fixed,
\begin{equation}
    \frac{d}{d\beta}q_r(\beta)
    =
    \operatorname{Cov}_{j\sim\pi_r(\beta)}
    \left(
        a_{r,j},s_{r,j}
    \right).
    \label{eq:covariance_identity}
\end{equation}
Consequently,
\begin{equation}
    q_r(\beta)-q_r(0)
    =
    \int_{0}^{\beta}
    \operatorname{Cov}_{j\sim\pi_r(z)}
    \left(
        a_{r,j},s_{r,j}
    \right)
    dz.
    \label{eq:integrated_covariance}
\end{equation}
\end{theorem}

A sufficient condition for nonnegative covariance at every
\(\beta\geq0\) is pairwise ranking alignment:
\begin{equation}
    (a_{r,i}-a_{r,j})
    (s_{r,i}-s_{r,j})
    \geq0,
    \qquad
    \forall i,j\in\mathcal J_r.
    \label{eq:ranking_alignment}
\end{equation}
Under this condition,
\begin{equation}
    q_r(\beta)\geq q_r(0).
    \label{eq:guided_improvement}
\end{equation}
With \(P_r(\beta)=(1-\eta)U+\eta Q_r(\beta)\), we obtain
\begin{equation}
    P_r(\beta)(\mathcal A_\gamma)
    -
    P_r(0)(\mathcal A_\gamma)
    =
    \eta
    \left[
        q_r(\beta)-q_r(0)
    \right]
    \geq0.
    \label{eq:mixture_ranking_improvement}
\end{equation}
Thus, under score--utility alignment, the advantage of score-based
reweighting over uniform weighting within \(\mathcal J_r\) transfers to
the actual restart distribution, scaled by \(\eta\). This result applies
only to the fixed retained set \(\mathcal J_r\): it does not guarantee
that the preceding Top-\(K\) filtering is beneficial, that the guided
proposal outperforms \(U\), or that regional scores predict objective
values. Nevertheless, verified observations provide an adaptive
correction mechanism by reinforcing empirically promising regions,
shifting restart probability toward data-supported areas, while the
baseline component preserves access beyond the guided proposal.

\begin{figure*}[t]
\centering
\includegraphics[width=\textwidth]{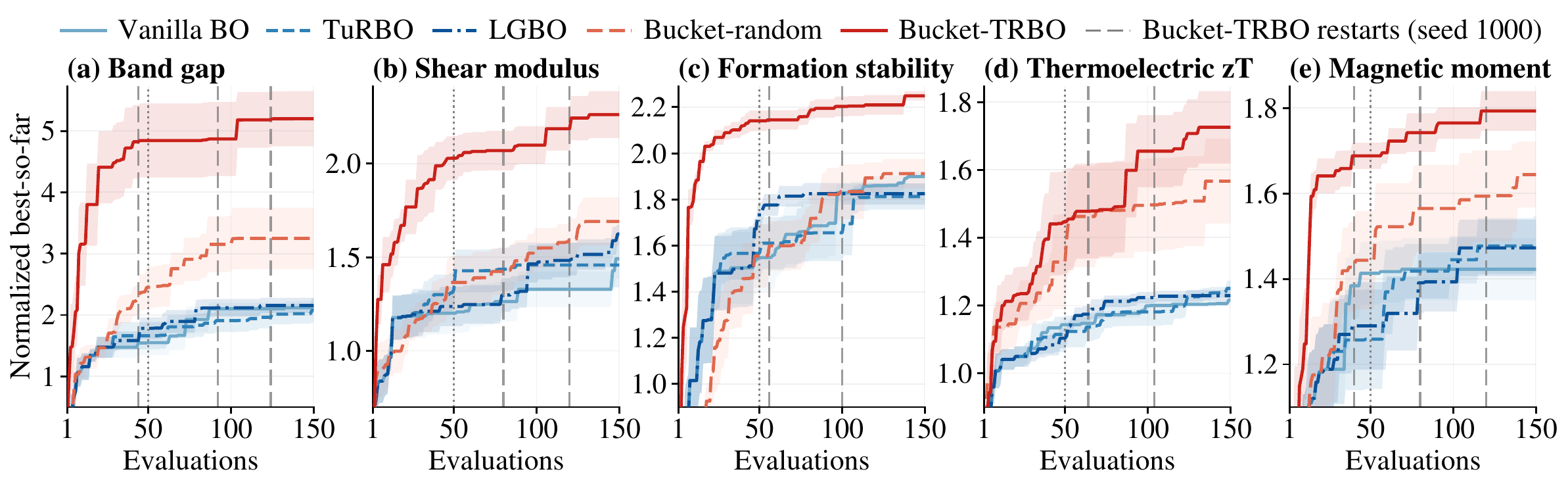}
\caption{Optimization performance across five tasks. Shaded regions indicate standard error over six independent seeds.}
\label{fig:main-results}
\end{figure*}

\begin{table*}[t]
    \centering
    \begin{tabular}{lrrrrr}
        \toprule
        Task & Vanilla & TuRBO & LGBO & Bucket-rand. & Bucket-TRBO \\
        \midrule
        Band gap
        & $1.29{\pm}0.15$
        & $1.36{\pm}0.17$
        & $1.35{\pm}0.12$
        & $1.62{\pm}0.18$
        & $\mathbf{3.91{\pm}0.49}$ \\
        Shear modulus
        & $1.10{\pm}0.08$
        & $1.14{\pm}0.08$
        & $1.11{\pm}0.08$
        & $1.10{\pm}0.10$
        & $\mathbf{1.70{\pm}0.12}$ \\
        Formation stability
        & $1.28{\pm}0.14$
        & $1.31{\pm}0.12$
        & $1.29{\pm}0.14$
        & $1.07{\pm}0.08$
        & $\mathbf{1.91{\pm}0.03}$ \\
        Thermoelectric $zT$
        & $1.03{\pm}0.01$
        & $1.03{\pm}0.03$
        & $1.02{\pm}0.02$
        & $1.18{\pm}0.07$
        & $\mathbf{1.24{\pm}0.09}$ \\
        Magnetic moment
        & $1.16{\pm}0.09$
        & $1.13{\pm}0.12$
        & $1.14{\pm}0.10$
        & $1.21{\pm}0.06$
        & $\mathbf{1.50{\pm}0.06}$ \\
        \bottomrule
    \end{tabular}
    \caption{Early-stage performance across five tasks. We report the mean and standard error of nAUC$_{50}$ over six seeds.}
    \label{tab:main-results}
\end{table*}

\section{Experiments}
\label{sec:experiments}

\begin{figure*}[t]
  \centering
  \includegraphics[width=\textwidth]{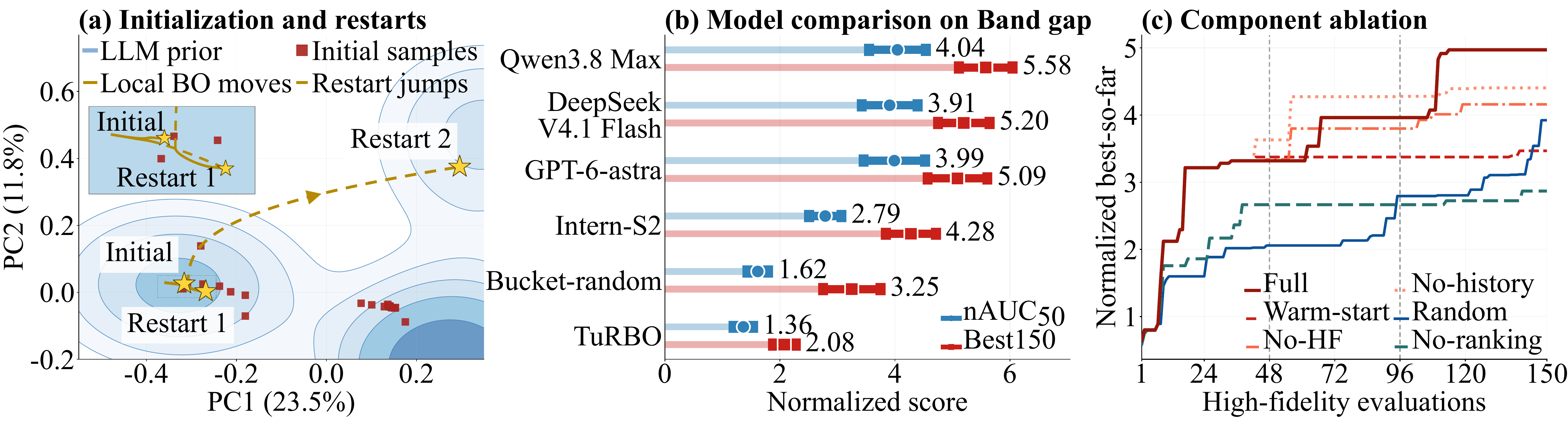}
  \caption{Band gap. (a) Restart trajectory. (b) Backbone comparison. (c) Warm-start-only and component ablations.}
  \label{fig:ablation}
\end{figure*}

\subsection{Experimental Setup}

\paragraph{Tasks and black-box oracles.}
We evaluate five composition tasks (Table~\ref{tab:main-results}) using frozen random forests~\cite{breiman2001random} trained on public materials data from matminer~\cite{ward2018matminer}.
We optimize elemental fractions on a sparse simplex with at most \(k\) active elements among \(d\).
We maximize the predicted band gap of inorganic materials \cite{Dunn2020Matbench}, shear modulus of superhard materials \cite{MansouriTehrani2018Superhard}, formation stability (negative formation enthalpy) \cite{Wang2021DFTCorrections}, thermoelectric figure of merit \(zT\) \cite{Gaultois2013Thermoelectric}, and Heusler alloy magnetic moment \cite{Borg2022Heusler}.
Appendix~\ref{sec:datasets} describes all five datasets and three additional tasks. Appendices~\ref{sec:supp_prompt} and~\ref{sec:supp_experiments} detail the prompts and experiments.

\paragraph{Baselines.}
\textbf{Vanilla BO} uses a global GP \cite{jones1998efficient,snoek2012practical}.
\textbf{TuRBO} uses adaptive trust regions with observation-driven restarts \cite{eriksson2019scalable}.
\textbf{LGBO} encodes LLM preferences through regional shifts in the GP prior mean \cite{yuan2026lgbo}.
\textbf{Bucket-Random} retains our restart procedure but replaces LLM recommendations with an equal number of random feasible compositions.
All methods use 24 initial points, 150 evaluations, the same feasibility operator, and six paired seeds.

\paragraph{Metrics and normalization.}
For each task \(j\), we evaluate the frozen oracle on \(100{,}000\)
scrambled Sobol points (seed zero) after the same top-\(k\) projection.
Let \(q_{05}^{(j)}\) and \(q_{95}^{(j)}\) denote the 5th and 95th
percentiles of these values. We define
\[
\widetilde y_{j,t}
=
\frac{y_{j,t}^\star-q_{05}^{(j)}}
     {q_{95}^{(j)}-q_{05}^{(j)}},
\qquad
\operatorname{nAUC}_{j,H}
=
\frac{1}{H}\sum_{t=1}^{H}\widetilde y_{j,t}.
\]
We use the same task-specific quantiles across methods and seeds without assuming a known optimum. We leave scores unclipped, so values above one indicate performance beyond the 95th percentile. We report the final normalized incumbent \(\operatorname{Best}_{150}=\widetilde y_{j,150}\).

\paragraph{Main results.}

All LLM-assisted methods default to DeepSeek V4.1 Flash.
Bucket-TRBO leads on all five tasks in mean nAUC$_{50}$ and Best$_{150}$ (Figure~\ref{fig:main-results}, Tables~\ref{tab:main-results} and~\ref{tab:supp_results}).
Its mean nAUC$_{50}$ exceeds TuRBO's by 20.4\% to 187.5\%, with the largest gain on Band gap.
On four tasks, Bucket-TRBO's mean best-so-far value after the initial 24 evaluations already exceeds that of TuRBO after all 150 evaluations.
On Band gap, the respective means are 4.41 and 2.08.
By evaluation 50, Bucket-TRBO surpasses TuRBO's final mean on all five tasks.

Using the same LLM, LGBO adjusts the GP prior mean, while Bucket-TRBO selects regions for initialization and restarts.
Across tasks, LGBO achieves mean nAUC$_{50}$ values close to those of TuRBO.
Comparing Bucket-TRBO with Bucket-Random holds the restart policy fixed and varies the source of the recommendations.
On Formation stability and Shear modulus, Bucket-Random trails TuRBO in mean nAUC$_{50}$, while Bucket-TRBO improves on TuRBO by 45.8\% and 49.1\%, respectively.
This contrast highlights the value of semantic information for locating promising regions early in the search.

Even a promising initial region may offer limited scope for further improvement.
At each restart, Bucket-TRBO uses the accumulated observations to update the LLM prompt and re-rank candidate regions.
Across 30 runs, 19 of 80 restart batches improved the incumbent directly.
In eight of these cases, local search improved it further before the next restart or the end of the run.
A restart can thus redirect local search when progress in the initial neighborhood slows.

\subsection{Ablation Studies}

Figure~\ref{fig:ablation}(a) traces two successful restarts on Band gap.
Initial samples cluster near LLM recommendations but extend beyond the densest regions.
Near the initial cluster, the first restart raises the best predicted band gap from 3.89 to 3.99.
Local search improves it to 4.53.
The second restart yields 5.38 in a distant region of the projection.
This trajectory shows how guided restarts can improve the incumbent directly and steer local search toward further gains.

\paragraph{LLM-backbone comparison.}
We compare four LLMs as sources of regional guidance for Bucket-TRBO on Band gap.
Figure~\ref{fig:ablation}(b) reports mean nAUC$_{50}$ and Best$_{150}$ for each backbone.
Qwen leads on both metrics, but mean nAUC$_{50}$ ranges only from 3.91 to 4.04 across Qwen, GPT, and DeepSeek.
Even Intern-S2, with the lowest mean nAUC$_{50}$ among the four, scores 2.79 versus 1.62 for Bucket-Random.
Although the gains vary by backbone, Bucket-TRBO consistently outperforms TuRBO and Bucket-Random on both metrics.

\paragraph{Restart-component ablation.}
To isolate the contribution of guided restarts, we compare Full with Warm-start and variants that remove individual components.
Figure~\ref{fig:ablation}(c) averages three selected runs with restarts fixed at evaluations 48 and 96.
Full and Warm-start use identical initial samples and perform similarly before the first restart.
After each restart, Full's mean best-so-far value rises and its lead over Warm-start widens, suggesting that guided restarts can yield repeated gains during the cold-start phase.
No-history and No-HF both finish below Full. Updating the prompt lets the LLM adapt its recommendations to new observations, while evidence-based re-ranking favors regions supported by high objective values.
Random and No-ranking also yield lower final means, suggesting that LLM recommendations help locate promising regions and kernel-based ranking directs evaluations toward regions with stronger consensus and empirical support.

\paragraph{Prompt sensitivity.}
We vary the wording and language of the prompt while keeping the LLM and optimization task fixed to test the stability of Bucket-TRBO's performance across prompts.
The English paraphrase leads on both metrics in Table~\ref{tab:prompt-sensitivity}.
Rephrasing the English prompt raises mean nAUC$_{50}$ from 3.66 to 4.78.
All six prompts yield higher mean scores than TuRBO and Bucket-Random on both metrics.
These results show that the gains persist across five languages, with their magnitude varying by prompt wording.

\begin{table}[t]
    \centering
    \begin{tabular}{lcc}
        \toprule
        Prompt & nAUC$_{50}$ & Best$_{150}$ \\
        \midrule
        Canonical English  & $3.660{\pm}0.356$ & $5.329{\pm}0.408$ \\
        English paraphrase & $4.778{\pm}0.493$ & $5.850{\pm}0.377$ \\
        Chinese            & $4.268{\pm}0.646$ & $5.294{\pm}0.612$ \\
        Spanish            & $4.521{\pm}0.681$ & $5.508{\pm}0.517$ \\
        French             & $3.878{\pm}0.386$ & $5.064{\pm}0.357$ \\
        Japanese           & $3.422{\pm}0.392$ & $4.485{\pm}0.524$ \\
        \bottomrule
    \end{tabular}
    \caption{Prompt sensitivity on Band gap. We report means and standard errors over six seeds.}
    \label{tab:prompt-sensitivity}
\end{table}

\section{Conclusion}

We introduced Bucket-TRBO, a support-preserving LLM-guided restart framework for high-dimensional Bayesian optimization.
It uses semantic priors to guide initialization and incorporates observations to refine region selection at restarts.
We show that global exploration keeps target regions reachable under misleading guidance and characterize when score-based reweighting improves hitting probability.
On five composition benchmarks, Bucket-TRBO accelerates early progress and improves final solution quality.
Guided restarts can yield repeated gains during cold start, both directly and through local search.
Ablations highlight the roles of semantic guidance and evidence-based ranking. Gains persist across LLMs and prompts.
These findings support combining LLM-guided exploration with observation-driven local optimization for scientific discovery.

\section*{Acknowledgments}
This work was supported by Shanghai Artificial Intelligence Laboratory.

\bibliography{bucket_mf_trbo_refs}

\clearpage
\appendix
\raggedbottom
\twocolumn[{
\section{Benchmark Datasets}
\label{sec:datasets}

Tables~\ref{tab:data-gap}--\ref{tab:data-moment} describe the five tasks in Section~\ref{sec:experiments}.
Tables~\ref{tab:data-perovskite}--\ref{tab:data-glass} cover the three additional tasks in Appendix~\ref{sec:supp_experiments}.
Each caption gives the dataset name in matminer~\cite{ward2018matminer}.
For each dataset, we count the records with a reported target and the distinct elements \(d\) in those records. We give the range of the source labels in their original units before any sign change or normalization.
For every task, the fractions satisfy \(\sum_i x_i=1\).
The sparsity limit \(k\) applies only to proposals, so a source formula may contain more than \(k\) elements.
Hats denote predictions from the frozen random forest.
\par\medskip
}]

\newenvironment{datasetprofile}[1]{%
  \par\medskip\noindent\begin{minipage}{\linewidth}%
  \captionsetup{justification=centering}%
  {\large\bfseries #1\par}\smallskip\noindent%
}{%
  \end{minipage}\par\bigskip
}
\newenvironment{datasetspec}[3]{%
  \par\medskip\centering\small
  \setlength{\tabcolsep}{2pt}%
  \renewcommand{\arraystretch}{1.22}%
  \begin{tabular*}{\linewidth}{@{\extracolsep{\fill}}p{0.35\linewidth}p{0.226\linewidth}r@{}}%
  \toprule
  Variable & Type & Range or value \\
  \midrule
  Labeled records & Count & #1 \\
  Elements \(d\) & Count & #2 \\
  \midrule
  Fraction \(x_i\) & Continuous & \([0,1]\) \\
  Active elements & Integer & \(1\)--\(#3\) \\
  \midrule
}{%
  \bottomrule
  \end{tabular*}\par
}

\begin{datasetprofile}{Band gap}
Matbench reports experimental band gaps for 4,604 inorganic compositions~\cite{Zhuo2018BandGap,Dunn2020Matbench}.
Matbench excludes compositions for which the reported gaps differ by more than \(0.1\)~eV and retains the measurement closest to the mean for each remaining composition.
The resulting set includes 1,041 binary, 2,287 ternary, and 1,276 quaternary compounds.
The largest measured gap is \(11.7\)~eV for LiF, which the oracle represents by \(x_{\mathrm{Li}}=x_{\mathrm{F}}=0.5\) and zero fractions for the other 79 elements.
\begin{datasetspec}{4,604}{81}{4}
\texttt{gap expt} & Measured & \(0\)--\(11.70\) eV \\
\(\widehat E_g(x)\) & Objective & Maximize \\
\end{datasetspec}
\captionof{table}{Band gap.\\\texttt{matbench\_expt\_gap}}
\label{tab:data-gap}
\end{datasetprofile}

\begin{datasetprofile}{Shear modulus}
The Brgoch dataset pairs 2,574 materials with bulk and shear moduli from calculations of their elastic properties~\cite{MansouriTehrani2018Superhard}.
The 1,344 binary and 1,230 ternary entries span 62 elements.
We use the Voigt--Reuss--Hill shear modulus \(G\), which measures resistance to a change in shape under shear.
For example, the entry for \(\mathrm{TiB}_2\) gives \(G=252.74\)~GPa. Its formula maps to \(x_{\mathrm{Ti}}=1/3\) and \(x_{\mathrm B}=2/3\). The oracle uses these fractions alone, so two crystal structures with the same composition receive the same prediction.
\begin{datasetspec}{2,574}{62}{3}
\texttt{shear\_modulus} & Calculated & \(2.46\)--\(383.40\) GPa \\
\(\widehat G(x)\) & Objective & Maximize \\
\end{datasetspec}
\captionof{table}{Shear modulus.\\\texttt{brgoch\_superhard\_training}}
\label{tab:data-shear}
\end{datasetprofile}

\begin{datasetprofile}{Formation stability}
\citet{Wang2021DFTCorrections} compiled standard formation enthalpies at 298~K for 2,135 solid compounds spanning 79 elements.
The source includes 52 quaternary compounds, although the search admits at most three elements per proposal.
We negate the enthalpy to favor more exothermic formation from the constituent elements.
For example, the measured \(-4.49\)~eV/atom for \(\mathrm{CeF}_3\) becomes a target of \(+4.49\)~eV/atom. Formation enthalpy alone cannot establish stability against decomposition into competing compounds.
\begin{datasetspec}{2,135}{79}{3}
\texttt{expt\_form\_e} & Measured & \([-4.49,0.33]\) eV/atom \\
\(-\widehat{\Delta H}_{\mathrm f}(x)\) & Objective & Maximize \\
\end{datasetspec}
\captionof{table}{Formation stability.\\\texttt{expt\_formation\_enthalpy\_kingsbury}}
\label{tab:data-formation}
\end{datasetprofile}

\begin{datasetprofile}{Thermoelectric figure of merit}
Of the 1,093 measurements in the UCSB thermoelectric collection, 714 report a finite \(zT\) for a total of 197 distinct formulas~\cite{Gaultois2013Thermoelectric}.
The dimensionless figure of merit \(zT=S^2\sigma T/\kappa\) combines the Seebeck coefficient \(S\), electrical conductivity \(\sigma\), absolute temperature \(T\), and thermal conductivity \(\kappa\).
For \(\mathrm{Cu}_{1.98}\mathrm{Se}\), the reported \(zT\) rises from \(0.154\) at 300~K to \(1.231\) at 1,000~K. Both records have the same input vector, so the oracle cannot distinguish their operating temperatures.
\begin{datasetspec}{714}{52}{4}
\texttt{zT} & Measured & \(0\)--\(2.272\) \\
\(\widehat{zT}(x)\) & Objective & Maximize \\
\end{datasetspec}
\captionof{table}{Thermoelectric \(zT\).\\\texttt{ucsb\_thermoelectrics}}
\label{tab:data-zt}
\end{datasetprofile}

\begin{datasetprofile}{Magnetic moment}
The University of Alabama Heusler database~\cite{Borg2022Heusler} provides density functional theory (DFT) calculations for 1,153 alloys.
The matminer release contains 576 full, 449 half, and 128 inverse Heusler entries.
We use the magnetic moment of each structure in Bohr magnetons (\(\mu_{\mathrm B}\)).
Site ordering matters even at fixed composition. For example, the full and inverse Heusler entries for \(\mathrm{Mn}_2\mathrm{CoAl}\) have moments of \(7.56\) and \(2.00\,\mu_{\mathrm B}\), respectively. Both map to the same fractions, so the forest assigns a single predicted moment to the pair. The optimization cannot select a site ordering independently.
\begin{datasetspec}{1,153}{21}{3}
\texttt{mu\_b} & Calculated & \(0\)--\(8.158\,\mu_{\mathrm B}\) \\
\(\widehat\mu(x)\) & Objective & Maximize \\
\end{datasetspec}
\captionof{table}{Magnetic moment.\\\texttt{heusler\_magnetic}}
\label{tab:data-moment}
\end{datasetprofile}

\begin{datasetprofile}{Perovskite band gap}
The double-perovskite collection contains 1,306 oxides with electronic gaps calculated using the GLLB-SC potential~\cite{Pilania2016}.
Each formula specifies four cation sites and six oxygen atoms, \(A_1 B_1 A_2 B_2 \mathrm{O}_6\).
Repeated cations give 197 formulas with four distinct elements, while the other 1,109 contain five.
For example, \(\mathrm{CaSiYAlO}_6\) has a calculated gap of \(8.34\)~eV. Its composition vector assigns \(0.6\) to oxygen and \(0.1\) to each cation. We discard the site labels when forming this vector.
The search allows up to five active fractions and does not enforce the original site occupancies or oxygen stoichiometry.
\begin{datasetspec}{1,306}{29}{5}
\texttt{gap gllbsc} & Calculated & \(0.107\)--\(8.343\) eV \\
\(\widehat E_g(x)\) & Objective & Maximize \\
\end{datasetspec}
\captionof{table}{Perovskite band gap.\\\texttt{double\_perovskites\_gap}}
\label{tab:data-perovskite}
\end{datasetprofile}

\begin{datasetprofile}{Piezoelectric modulus}
The Materials Project piezoelectric dataset contains DFT calculations for 941 crystal structures spanning 78 elements~\cite{deJong2015Piezo}.
Each record includes a tensor that describes how strain induces an electric polarization.
We use the maximum longitudinal piezoelectric modulus, a scalar obtained by finding the direction of greatest longitudinal response for each structure.
For instance, two AlN structures have reported moduli of \(0.286\) and \(1.461\)~C/m\(^2\). The oracle predicts one value for the equiatomic Al--N composition. The search varies the elemental fractions, while the maximization over directions is already part of the target.
\begin{datasetspec}{941}{78}{3}
\texttt{eij\_max} & Calculated & \([6{\times}10^{-6},46.19]\) C/m\(^2\) \\
\(\widehat e_{\max}(x)\) & Objective & Maximize \\
\end{datasetspec}
\captionof{table}{Piezoelectric modulus.\\\texttt{piezoelectric\_tensor}}
\label{tab:data-piezo}
\end{datasetprofile}

\begin{datasetprofile}{Glass formation}
Matbench derives 5,680 distinct alloy compositions from the Landolt--B\"ornstein collection of amorphous alloys~\cite{Dunn2020Matbench}.
It retains compositions whose experimental reports agree on whether the alloy formed a fully amorphous phase.
The resulting labels comprise 4,035 positive and 1,645 negative examples.
The alloys \(\mathrm{Al}_{12}\mathrm{Cr}_3\mathrm{Si}_5\) and \(\mathrm{Al}_{12}\mathrm{Cr}_5\mathrm{Si}_3\) illustrate the sensitivity to composition. Interchanging the chromium and silicon fractions changes the recorded label from positive to negative. We maximize the forest's predicted probability of the positive class.
The upper bound of one limits the improvement possible once a run has found a composition with a high predicted probability.
\begin{datasetspec}{5,680}{55}{3}
\texttt{gfa} & Binary label & \(\{0,1\}\) \\
\(\widehat p(\mathrm{gfa}=1\mid x)\) & Probability & \([0,1]\), maximize \\
\end{datasetspec}
\captionof{table}{Glass formation.\\\texttt{matbench\_glass}}
\label{tab:data-glass}
\end{datasetprofile}

\clearpage
\flushbottom

\section{Theoretical Analysis}
\label{sec:supp_theory}

We prove Theorems~\ref{thm:batch_coverage} and~\ref{thm:covariance} from Section~\ref{sec:theory} and derive two corollaries on score--utility alignment and batch-level hitting probability.

\subsection{Proof of Theorem~\ref{thm:batch_coverage} (Batch Coverage)}
\label{sec:supp_coverage}

Let \(\mathcal H_r\) denote the information available before sampling at restart \(r\), including the verified history, the current LLM randomness, the selected centers and scores, the guided proposal \(Q_r\), and the batch size \(b_r\). The batch size may depend on the history and vary across restarts.
Conditioned on \(\mathcal H_r\),
\begin{equation}
    X_{r,1},\ldots,X_{r,b_r}
    \overset{\mathrm{i.i.d.}}{\sim}P_r.
    \label{eq:supp_batch_sampling}
\end{equation}

Let \(\mathcal A_\gamma\) and \(S_r\) be the target region and batch hitting event in Theorem~\ref{thm:batch_coverage}.
We assume \(0\leq\eta<1\) and use the lower bound \(U(\mathcal A_\gamma)\geq\underline u>0\) from Assumption~\ref{ass:baseline_reachability}.

\begin{proof}
For the target region,
\begin{align}
    P_r(\mathcal A_\gamma)
    &=
    (1-\eta)U(\mathcal A_\gamma)
    +
    \eta Q_r(\mathcal A_\gamma)
    \\
    &\geq
    (1-\eta)\underline u.
\end{align}
The inequality follows from Assumption~\ref{ass:baseline_reachability} and \(Q_r(\mathcal A_\gamma)\geq0\).
Conditional independence of the \(b_r\) seeds gives
\begin{align}
    \mathbb P(S_r^c\mid\mathcal H_r)
    &=
    [1-P_r(\mathcal A_\gamma)]^{b_r}
    \\
    &\leq
    [1-(1-\eta)\underline u]^{b_r},
\end{align}
which proves Equation~\eqref{eq:batch_coverage_bound}.

Let \(c=1-(1-\eta)\underline u\). Index the restart seeds in order of sampling. Let \(E_m\) denote the event that at least \(m\) seeds are drawn and the first \(m\) all miss \(\mathcal A_\gamma\), with \(E_0\) certain. Given the history before each draw, including earlier draws in the same batch, the conditional miss probability is at most \(c\). Thus
{
\[
    \mathbb P(E_m)\leq c\,\mathbb P(E_{m-1})\leq c^m.
\]}
If the first \(R\) restarts all occur and miss, then \(E_{B_R}\) occurs. This proves Equation~\eqref{eq:finite_seed_bound} for a fixed horizon and the stated joint bound under adaptive stopping.

For indefinitely continued restarts with \(b_r\geq b_{\min}\),
\[
    \mathbb P(T_{\mathrm{hit}}>R)
    \leq
    \left(c^{b_{\min}}\right)^R.
\]
Equation~\eqref{eq:expected_restart_bound} follows from the tail-sum
identity.
\end{proof}

\begin{remark}[History-dependent target regions]
The one-stage result also applies to an
\(\mathcal H_r\)-measurable target region \(\mathcal A_r\), such as
\[
    \mathcal A_r
    =
\{x:f(x)\geq y_{n_r}^{\star}+\delta\}.
\]
If \(U(\mathcal A_r)\geq\underline u\) almost surely, then
Equation~\eqref{eq:batch_coverage_bound} remains valid with
\(\mathcal A_\gamma\) replaced by \(\mathcal A_r\).
\end{remark}

\subsection{Proof of Theorem~\ref{thm:covariance} (Covariance Identity)}
\label{sec:supp_covariance}

Condition on the retained index set \(\mathcal J_r\) and relabel its \(B=K_r=|\mathcal J_r|\) centers as \(c_{r,1},\ldots,c_{r,B}\), keeping repeated centers as separate components.
Let \(G_{r,j}=G_h(\cdot\mid c_{r,j})\) be the guided component
associated with center \(j\), and define
\begin{equation}
    a_{r,j}
    =
    G_{r,j}(\mathcal A_\gamma),
    \qquad
    s_{r,j}=s_r(c_{r,j}).
\end{equation}
For \(\beta\geq0\), let
\begin{equation}
    \pi_{r,j}(\beta)
    =
    \frac{\exp(\beta s_{r,j})}
    {\sum_{k=1}^{B}\exp(\beta s_{r,k})},
\end{equation}
and
\begin{equation}
    q_r(\beta)
    =
    \sum_{j=1}^{B}
    \pi_{r,j}(\beta)a_{r,j}.
\end{equation}
The implemented proposal corresponds to \(\beta=1/\tau\), whereas
\(q_r(0)\) uniformly mixes the same selected components.

\begin{proof}
Suppressing the restart index, differentiation of the softmax gives
\begin{equation}
    \pi_j'(\beta)
    =
    \pi_j(\beta)
    \left(
        s_j-\sum_k\pi_k(\beta)s_k
    \right).
\end{equation}
Consequently,
\begin{align}
    q'(\beta)
    &=
    \sum_j a_j\pi_j'(\beta)
    \\
    &=
    \sum_j\pi_j a_js_j
    -
    \left(\sum_j\pi_j a_j\right)
    \left(\sum_k\pi_k s_k\right)
    \\
    &=
    \operatorname{Cov}_{j\sim\pi(\beta)}(a_j,s_j).
\end{align}
Integration from \(0\) to \(\beta\) proves
Equation~\eqref{eq:integrated_covariance}.
\end{proof}

\begin{corollary}[Rank-aligned scores]
If
\begin{equation}
    (a_{r,i}-a_{r,j})
    (s_{r,i}-s_{r,j})
    \geq0,
    \qquad
    \forall i,j,
\end{equation}
then
\begin{equation}
    q_r(\beta)\geq q_r(0),
    \qquad
    \forall\beta\geq0.
\end{equation}
\end{corollary}

\begin{proof}
For any probability vector \(\pi\),
\[
    \operatorname{Cov}_{j\sim\pi}(a_j,s_j)
    =
    \frac{1}{2}
    \sum_{i,j}
    \pi_i\pi_j
    (a_i-a_j)(s_i-s_j).
\]
The pairwise alignment condition makes every summand nonnegative.
\end{proof}

\begin{corollary}[Batch-level ranking improvement]
\label{cor:batch_ranking}
Let $\beta=1/\tau$ denote the inverse temperature of the softmax
weighting. Define
\begin{equation}
    p_r(\beta)
    =
    (1-\eta)U(\mathcal A_\gamma)
    +
    \eta q_r(\beta),
\end{equation}
where \(q_r(\beta)\) denotes the hitting probability of the guided proposal. The probability that at least one seed in a restart batch
of size $b_r$ reaches the target region is
\begin{equation}
    \zeta_r(\beta)
    =
    1-[1-p_r(\beta)]^{b_r}.
\end{equation}
Then
\begin{equation}
    \frac{d}{d\beta}\zeta_r(\beta)
    =
    b_r\eta
    [1-p_r(\beta)]^{b_r-1}
    \operatorname{Cov}_{j\sim\pi_r(\beta)}
    (a_{r,j},s_{r,j}).
\end{equation}
Consequently, if
\[
\operatorname{Cov}_{j\sim\pi_r(\beta)}
(a_{r,j},s_{r,j})\geq0,
\]
for every \(\beta\) in an interval, the batch hitting probability is nondecreasing on that interval.
\end{corollary}

\begin{proof}
Taking the derivative of $\zeta_r(\beta)$ with respect to $\beta$ gives
\begin{equation}
\frac{d}{d\beta}\zeta_r(\beta)
=
b_r[1-p_r(\beta)]^{b_r-1}
\frac{d}{d\beta}p_r(\beta).
\end{equation}
Since the baseline term $U(\mathcal A_\gamma)$ does not depend on
$\beta$,
\begin{equation}
\frac{d}{d\beta}p_r(\beta)
=
\eta
\frac{d}{d\beta}q_r(\beta).
\end{equation}
By Theorem~\ref{thm:covariance},
\begin{equation}
\frac{d}{d\beta}q_r(\beta)
=
\operatorname{Cov}_{j\sim\pi_r(\beta)}
(a_{r,j},s_{r,j}).
\end{equation}
Substituting this equality into the derivative of
$\zeta_r(\beta)$ yields
\begin{equation}
\frac{d}{d\beta}\zeta_r(\beta)
=
b_r\eta
[1-p_r(\beta)]^{b_r-1}
\operatorname{Cov}_{j\sim\pi_r(\beta)}
(a_{r,j},s_{r,j}),
\end{equation}
which proves the result.
\end{proof}


\section{LLM Configuration and Prompt Details}
\label{sec:supp_prompt}

Unless otherwise specified, Bucket-TRBO queries the LLM at initialization and at each restart. The default backbone is DeepSeek V4.1 Flash with thinking disabled.
At initialization, the prompt specifies the target property and indicates that no observations are available. When the LLM is queried at a restart, the prompt includes the task description and the six best observations to date, each represented by a composition--objective pair. These pairs are sorted in descending order of objective value. The new recommendations replace the previous set. For the controlled robustness experiments, we instead reuse the initial recommendations as described below.
We use the following canonical English prompt.
\begin{quote}
\small
\begin{minipage}{\linewidth}\raggedright System message\\
\texttt{
You are an expert materials chemist running an optimization campaign.\\
Propose concrete candidate inorganic compositions to maximize the target\\
property. Use only standard element symbols. Reply ONLY valid JSON:\\
\{"candidates":[\\
\{"elements":["La","Cu","O"],\\
"fractions":[2,1,4]\}, ...]\}
}
\end{minipage}\end{quote}
\begin{quote}
\small
\begin{minipage}{\linewidth}\raggedright User-message template\\
\texttt{
TASK: <task-specific target-property description>.\\[2pt]
EXPERIMENTS SO FAR\\
(composition -> measured value, higher=better):\\
<up to six best verified compositions and values>\\[2pt]
Propose \(N_{\mathrm{rec}}\) NEW, DIVERSE compositions you believe will EXCEED the best so\\
far. Favor chemistry consistent with what worked; explore where promising.\\
Reply ONLY the JSON.
}
\end{minipage}\end{quote}
At initialization, we replace the history heading and entries with \texttt{(No experiments yet - this is the first batch.)}.

The LLM proposes compositions using standard element symbols. The decoder maps recognized symbols in the JSON response to the task-specific coordinates, ignores unknown elements, and assigns unit weights to missing fractions. It discards candidates with no recognized elements or a nonpositive total weight, then normalizes the remaining candidates and projects them onto the top-\(k\) simplex.
In the main experiments, we request \(N_{\mathrm{rec}}\) recommendations and retain all valid candidates, including repetitions, so the actual count may vary. We allow up to two format retries following a parsing failure.

Bucket-Random replaces LLM recommendations with \(N_{\mathrm{rec}}\) random candidates drawn from the sparse simplex and uses the same scoring, sampling, and local optimization procedures.

\section{Experimental Details}
\label{sec:supp_experiments}

\subsection{Algorithm Parameters}
\label{sec:supp_hyperparameters}

\begin{table}[ht]
\centering

\small
\setlength{\tabcolsep}{3pt}
\begin{tabular*}{\columnwidth}{@{\extracolsep{\fill}}llr@{}}
\toprule
Symbol & Role & Default \\
\midrule
\(N_{\mathrm{rec}}\) & Recommendations per query & 40 \\
\(K\) & Maximum retained buckets & 8 \\
\(k\) & Maximum active elements & Task-specific \\
\(h\) & Bandwidth and perturbation scale & 0.1 \\
\(W\) & Verified-evidence weight & 10 \\
\(\tau\) & Softmax temperature & 1 \\
\(\eta\) & Guided sampling probability & 0.3 \\
\(n_0\) & Initial evaluations & 24 \\
\(b\) & Evaluations per restart & 24 \\
\(q\) & Local TuRBO batch size & 4 \\
\(L_0\) & Initial trust-region length & 0.8 \\
\(L_{\max}\) & Maximum trust-region length & 1.6 \\
\(L_{\min}\) & Collapse threshold & \(2^{-7}\) \\
\(F\) & Failure tolerance & \(\max(4,\lceil d/4\rceil)\) \\
\(T\) & Total evaluation budget & 150 \\
\bottomrule
\end{tabular*}
\caption{Default parameters of Bucket-TRBO. For \(L_{\min}\) and \(F\), we report the initial values before adaptive updates.}
\label{tab:supp_hyperparameters}
\end{table}

Table~\ref{tab:supp_hyperparameters} uses \(d\) for the number of available elements and \(k\) for the maximum number of active elements. Appendix~\ref{sec:datasets} lists both values for each task.
In the main experiments, we adapt the restart timing and use the same batch size at initialization and at each restart (\(n_0=b\)). These batches and all local evaluations count toward the total budget \(T\).

\begin{table*}[t]
\centering

\begin{tabular}{lrrrrr}
\toprule
Task & Vanilla & TuRBO & LGBO & Bucket-rand. & Bucket-TRBO\\
\midrule
Band gap & $2.12{\pm}0.11$ & $2.08{\pm}0.20$ & $2.16{\pm}0.12$ & $3.25{\pm}0.50$ & $\mathbf{5.20{\pm}0.45}$ \\
Shear modulus & $1.49{\pm}0.11$ & $1.46{\pm}0.12$ & $1.62{\pm}0.05$ & $1.69{\pm}0.13$ & $\mathbf{2.26{\pm}0.12}$ \\
Formation stability & $1.90{\pm}0.02$ & $1.81{\pm}0.06$ & $1.82{\pm}0.05$ & $1.91{\pm}0.06$ & $\mathbf{2.25{\pm}0.02}$ \\
Thermoelectric \(zT\) & $1.22{\pm}0.01$ & $1.25{\pm}0.02$ & $1.23{\pm}0.02$ & $1.57{\pm}0.13$ & $\mathbf{1.73{\pm}0.11}$ \\
Magnetic moment & $1.42{\pm}0.07$ & $1.48{\pm}0.07$ & $1.47{\pm}0.07$ & $1.64{\pm}0.08$ & $\mathbf{1.79{\pm}0.05}$ \\
\midrule
Perovskite band gap & $1.12{\pm}0.01$ & $1.14{\pm}0.01$ & $1.15{\pm}0.01$ & $1.14{\pm}0.01$ & $\mathbf{1.15{\pm}0.01}$ \\
Piezoelectric modulus & $15.63{\pm}0.70$ & $12.91{\pm}0.72$ & $13.59{\pm}0.86$ & $14.55{\pm}2.21$ & $\mathbf{17.04{\pm}0.84}$ \\
Glass formation & $1.09{\pm}0.01$ & $1.09{\pm}0.01$ & $1.11{\pm}0.00$ & $1.09{\pm}0.01$ & $\mathbf{1.11{\pm}0.00}$ \\
\bottomrule
\end{tabular}
\caption{Normalized best value after 150 evaluations (\(\mathrm{Best}_{150}\)), mean \(\pm\) standard error across six runs per method. Bold indicates the highest unrounded mean per task. Normalized scores above 1 correspond to values above the 95th percentile of the reference distribution.}
\label{tab:supp_results}
\end{table*}

\subsection{Gaussian Process and TuRBO Implementation}

We fit BoTorch's \texttt{SingleTaskGP} to standardized objective values by maximizing the exact marginal likelihood. For large training sets, we retain the most recent observations and the incumbent.
At each TuRBO iteration, we generate Sobol candidates in the trust region. We perturb each coordinate with probability \(\min(20/d,1)\), selecting at least one per candidate. For Thompson sampling, we draw one function from the GP posterior and evaluate the \(q\) candidates with the highest sampled values, subject to the remaining budget.

A batch succeeds if its best value exceeds the incumbent by more than the improvement threshold. Consecutive successes double the trust-region length up to \(L_{\max}\) once the success tolerance is reached. After \(F\) consecutive failures, the length halves.
At the start of each episode and after sustained failures, we estimate how many further unsuccessful batches would cause the trust region to collapse. If this would leave too few evaluations for a restart, we reduce \(F\), raise \(L_{\min}\), or both. A restart requires \(L<L_{\min}\) and \(T-n_r\geq b\). We then center the region on the best design observed so far. When fewer than \(b\) evaluations remain, local search uses the remaining budget.

\subsection{Oracles and Evaluation Protocol}

For each of the eight tasks in Appendix~\ref{sec:datasets}, we train a random forest of 200 trees with unrestricted depth on all source records with a reported target. The forest remains fixed throughout optimization and takes elemental fractions as input.
In the implementation, each observation is associated with a proposal vector \(z\in[0,1]^d\) and its feasible composition \(x=\Pi_{\mathcal X}(z)\). The oracle evaluates \(x\), while GP fitting and trust-region updates use \(z\). When a past observation serves as a bucket center or contributes to a bucket score, we use its proposal vector \(z\). We clip coordinates to \([0,1]\), retain the \(k\) largest entries, and normalize them to sum to one. If all retained entries are zero, we assign each a weight of \(1/k\). The baseline \(U\) samples \(k\) distinct elements uniformly and normalizes independent uniform weights on \([0,1]\).

Vanilla BO, TuRBO, and LGBO use Sobol initialization. Bucket-TRBO and Bucket-Random sample their initial batches from the mixture \(P_0\).
We report \(\mathrm{nAUC}_{50}\) and \(\mathrm{Best}_{150}\), plus \(\mathrm{nAUC}_{150}\) for robustness.

\subsection{Ablation Settings}
\label{sec:supp_reproducibility}

On Band gap, Figure~\ref{fig:ablation}(a) illustrates two successful restarts within a single run. Figure~\ref{fig:ablation}(b) compares four LLMs (medium reasoning effort for GPT, thinking disabled for the others). Table~\ref{tab:prompt-sensitivity} varies the wording and language of the system and user messages. We generate fresh LLM recommendations for each prompt variant, including the canonical English prompt.

Figure~\ref{fig:ablation}(c) compares Bucket-TRBO (\textbf{Full}) with five variants at fixed restarts after 48 and 96 evaluations. Each curve shows the mean raw best-so-far value across three illustrative runs.

\textbf{Warm-start} isolates restart guidance by sharing Full's initial samples and restarting uniformly in the unit cube before projection. \textbf{Random} replaces LLM recommendations with random feasible compositions, retaining bucket scoring and sampling. \textbf{No-ranking} replaces Top-\(K\) selection and softmax weighting with uniform sampling over all candidate centers in the guided component.

Two variants distinguish how history informs restarts. \textbf{No-history} omits past observations only from the LLM prompt. \textbf{No-HF} keeps them in the prompt but removes their use as additional centers and as evidence for bucket scores.

\subsection{Additional Experimental Results}
\label{sec:supp_all_results}

Bucket-TRBO leads in both mean \(\mathrm{nAUC}_{50}\) (Table~\ref{tab:main-results}) and mean \(\mathrm{Best}_{150}\) (Table~\ref{tab:supp_results}) on all five main tasks. On Band gap, its mean best value after 24 initial evaluations (4.41) already exceeds Bucket-Random's final mean (3.25). Since both methods use the same bucket sampling procedure, this early advantage suggests that LLM proposals help locate promising regions before local search begins. The further gain to 5.20 illustrates how subsequent optimization builds on this head start.
On Shear modulus and Formation stability, Bucket-Random finishes ahead of TuRBO despite trailing in mean \(\mathrm{nAUC}_{50}\). Both methods use adaptive restarts. Bucket-Random also uses favorable past observations as bucket centers and as evidence for scoring buckets, which may help direct later restarts toward more promising regions. Keeping the restart policy fixed and replacing random proposals with LLM recommendations reverses the early deficit, giving Bucket-TRBO an advantage over TuRBO in both mean \(\mathrm{nAUC}_{50}\) and mean \(\mathrm{Best}_{150}\).

On Piezoelectric modulus, Bucket-TRBO improves mean \(\mathrm{Best}_{150}\) by about \(9\%\) over the strongest baseline (Vanilla BO). On Perovskite band gap, although the final performance is comparable across methods, Bucket-TRBO establishes a clear early advantage, surpassing Vanilla BO's mean best value at 150 evaluations with only 50 evaluations and ultimately achieving the highest mean final performance. On Glass formation, where the bounded probability objective leads to saturation across methods, Bucket-TRBO reaches a mean best raw probability of 0.994 after only 24 initial evaluations and ultimately attains the theoretical upper bound of 1 in every run. These results suggest that Bucket-TRBO can accelerate the discovery of high-quality solutions even when the room for further improvement is limited.

\subsection{Guidance Strength and Robustness Analysis}
\label{sec:supp_guidance_robustness}

\begin{figure}[t]
\centering
\includegraphics[width=\columnwidth]{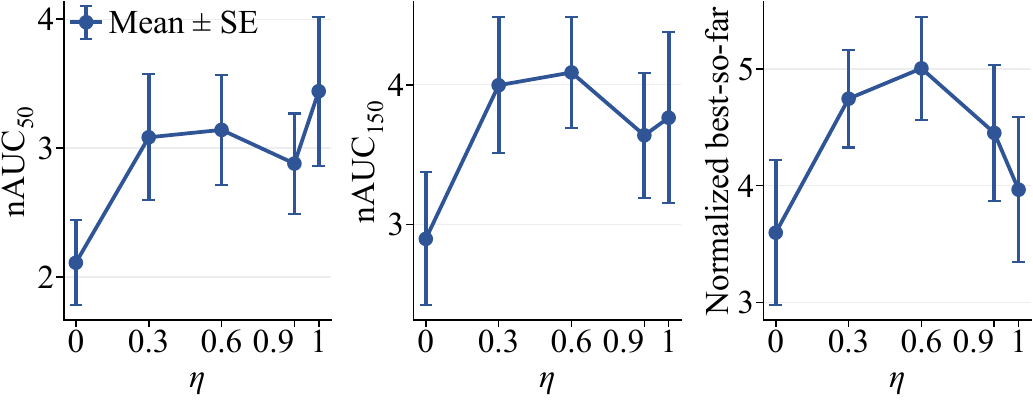}
\caption{Guidance strength on Band gap with Intern-S2. Larger \(\eta\) favors guided sampling. Error bars indicate one standard error.}
\label{fig:eta_sensitivity}
\end{figure}

\begin{figure}[t]
\centering
\includegraphics[width=\columnwidth]{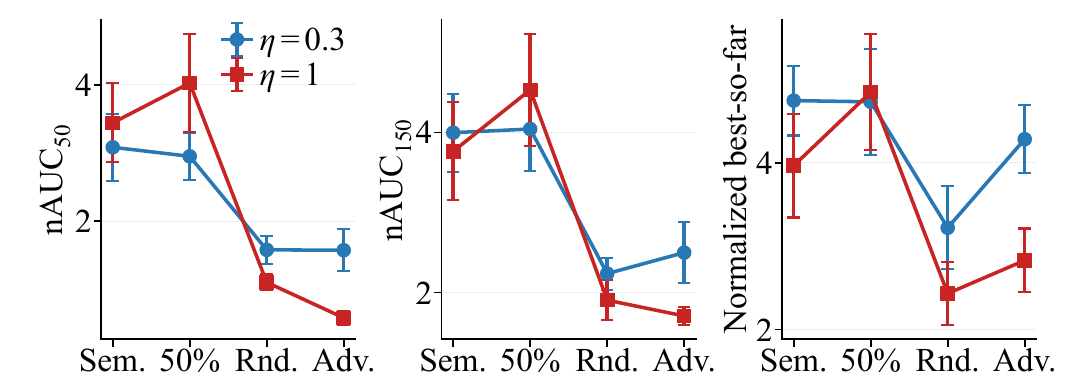}
\caption{Robustness on Band gap with Intern-S2. Sem., 50\%, Rnd., and Adv. denote intact recommendations, half random replacement, full random replacement, and adversarial replacement, respectively. Error bars show one standard error.}
\label{fig:corruption_robustness}
\end{figure}

To isolate the effects of guidance strength and recommendation quality on Band gap, we obtain 40 initial recommendations from Intern-S2 (thinking disabled) for each of six cases. In Figure~\ref{fig:corruption_robustness}, we replace 20 or 40 recommendations with random compositions. For adversarial guidance, we replace all 40 with the lowest-scoring \(1\%\) of a pool of 4,000 random compositions evaluated offline outside the optimization budget.

Within each condition, we use the resulting list for all tested \(\eta\) values and reuse it at every restart without querying the LLM again. At each restart, the optimizer still uses accumulated observations to update the historical centers and recompute bucket scores. Full guidance (\(\eta=1\)) removes the global component \(U\), so the coverage guarantee of Theorem~\ref{thm:batch_coverage} no longer applies.

With intact recommendations (Figure~\ref{fig:eta_sensitivity}), every positive \(\eta\) tested improves mean \(\mathrm{nAUC}_{50}\) and \(\mathrm{Best}_{150}\) over \(\eta=0\). Full guidance maximizes mean \(\mathrm{nAUC}_{50}\), but \(\eta=0.6\) yields the highest mean \(\mathrm{nAUC}_{150}\) and \(\mathrm{Best}_{150}\). These results suggest that concentrating samples near recommended regions speeds early progress, while global exploration can uncover alternatives.
In Figure~\ref{fig:corruption_robustness}, full guidance leads in mean \(\mathrm{nAUC}_{50}\) with intact or half-replaced recommendations. The ordering reverses under random and adversarial guidance, where \(\eta=0.3\) gains \(0.476\pm0.145\) and \(0.990\pm0.266\), respectively, over \(\eta=1\) (mean of paired differences \(\pm\) standard error). With half the recommendations replaced at random, the mixture loses only 0.31\% in mean \(\mathrm{Best}_{150}\) relative to intact recommendations. With fully random and adversarial replacements, its mean \(\mathrm{Best}_{150}\) exceeds that of full guidance by 32.4\% and 51.3\%, respectively (computed from unrounded means). Under adversarial guidance, mean \(\mathrm{nAUC}_{150}\) also rises from 1.708 to 2.500.

On Band gap, the mixture (\(\eta=0.3\)) achieves mean \(\mathrm{Best}_{150}\) values of 4.75 with intact recommendations, 4.73 with half replaced at random, 3.22 with all replaced at random, and 4.28 with adversarial replacements. All four means exceed the TuRBO reference (2.08) in Figure~\ref{fig:ablation}(b). Three also exceed Bucket-Random (3.25), while full random replacement falls short by only 0.03. In these cases, the mixture retains competitive final performance even when all recommendations are replaced.

Under full guidance, adversarial replacements yield a lower mean \(\mathrm{nAUC}_{50}\) than random replacements (0.59 vs.\ 1.10), yet a higher mean \(\mathrm{Best}_{150}\) (2.83 vs.\ 2.43). One possible explanation is that the adversarial procedure selects centers with low objective values without testing their neighborhoods. Nearby compositions may still perform well, and as observations accumulate, evidence-based bucket scoring and local search may help the optimizer recover from poor initial recommendations.

These observations are consistent with Theorem~\ref{thm:batch_coverage}. For \(\eta<1\), the global component preserves a positive probability of reaching any target region with positive mass under \(U\), even when the recommendations are misleading. The results illustrate how mixing guided sampling with global exploration can balance rapid early progress with robustness to imperfect priors.

\end{document}